%% file: main.tex
\documentclass[conference]{IEEEtran}
\usepackage{times}
\usepackage[numbers]{natbib}
\usepackage{multicol}
\usepackage{balance}
\usepackage{amsmath,amssymb,graphicx,booktabs,array,multirow}
\usepackage{capt-of,tikz,xcolor}
\definecolor{TSVThink}{HTML}{168BCE}
\definecolor{TSVSteer}{HTML}{FFB000}
\definecolor{TSVVerify}{HTML}{F04452}
\usepackage{colortbl,tabularx}
\usepackage{algorithm,algpseudocode}
\usepackage{wrapfig,needspace}
\usepackage{stfloats}
\input{table_style.tex}
\usetikzlibrary{arrows.meta,positioning,fit,calc,backgrounds}
\usepackage[bookmarks=true,hidelinks]{hyperref}
\hypersetup{pdftitle={Think, SteerACT, and Verify: Orchestrating Intent-Driven Robot Systems in Real Time},pdfauthor={Qianpu Sun, Jiajun Li, Ying Li, Ning Chen, He Zhang, Shanghang Zhang, Sirui Han}}
\newcommand{\compactfloatend}{\vspace{-12pt}}
\newcommand{\cfcell}[2]{#1\cfsep#2}

\begin{document}
\title{Think, SteerACT, and Verify: Orchestrating\\Intent-Driven Robot Systems in Real Time}
\author{%
\IEEEauthorblockN{Qianpu Sun\textsuperscript{1,$*$}, Jiajun Li\textsuperscript{2,$*$}, Ying Li\textsuperscript{1}, Ning Chen\textsuperscript{3}, He Zhang\textsuperscript{4,5}, Shanghang Zhang\textsuperscript{3}, Sirui Han\textsuperscript{1,$\dagger$}}
\IEEEauthorblockA{\vspace{2pt}\textsuperscript{1}\,The Hong Kong University of Science and Technology\qquad \textsuperscript{2}\,University of Hong Kong\\
\textsuperscript{3}\,Peking University\qquad \textsuperscript{4}\,Tencent Robotics X\qquad \textsuperscript{5}\,Futian Lab\\
\vspace{1pt}{\small \textsuperscript{$*$}\,Equal contribution\qquad \textsuperscript{$\dagger$}\,Corresponding author}}%
}
\maketitle
\thispagestyle{empty}
\begin{abstract}
End-to-end robot foundation models, such as vision--language--action (VLA) and world action models (WAMs), face two bottlenecks in long-horizon manipulation. First, fine-tuning pretrained backbones on robot data causes catastrophic forgetting. Second, jointly training vision, language, and action in one model creates prohibitive data demands. Meanwhile, existing hierarchical or modular pipelines remain cumbersome, relying on heavy VLA/WAM controllers or complex external toolchains with high latency. To address these limitations, we present Think, SteerACT, and Verify (TSV), a lightweight dual-timescale framework that keeps pretrained backbones frozen. Outside the control loop, Think plans instruction--focus subtasks and is invoked on demand only for goal review and replanning. At control rate, SteerACT guides a frozen visual encoder with spatial attention bias and anchored temporal memory (16.6\,ms per call; 11.5$\times$ and 34$\times$ lower per-call latency than $\pi_{0.5}$ and Fast-WAM), while Verify runs asynchronously on the same features to drive transitions and flush stale chunks. Across 7,050 simulation trials, our 470M-parameter policy achieves 98.70\% on LIBERO, 48.07\% on LIBERO-CF ($>$2$\times$ $\pi_{0.5}$), and 52.28\% on LIBERO-Dynamic. Moreover, trained on 450 real-robot demonstrations without VLA pretraining, TSV reaches 71.7\% across eight generalization probes (480 trials), outperforming $\pi_{0.5}$ by 27.1\%.
\end{abstract}

\IEEEpeerreviewmaketitle

\section{Introduction}

Vision--language--action (VLA) and world action models (WAMs) have substantially advanced robotic manipulation by combining pretrained representations with action learning~\citep{brohan2023rt2,pi2025pi05,yuan2026fastwam}. Yet long-horizon manipulation requires more than mapping instructions and single-frame observations to actions: it must combine high-level task reasoning with fast closed-loop control under shifting targets and failures.

In practice, however, fine-tuning foundation models on robot data causes catastrophic forgetting~\citep{hancock2026actions}. Moreover, training one policy end-to-end on paired vision, language, and action data causes scene--instruction--action configurations to grow combinatorially. The resulting lack of data diversity drives overfitting to visual shortcuts that override instructions~\citep{fang2026liberocf}, limiting generalization even as model size and data scale. Existing hierarchical and modular systems only partially address this gap. They either inherit monolithic VLA/WAM controllers~\citep{cao2026law}, leaving grounding and latency bottlenecks unresolved, or chain external tools (e.g., VLM, SAM, and trackers~\citep{mei2026hint}) whose added delay causes open-loop chunks to lag behind dynamic scenes~\citep{black2025rtc}.

\begin{figure*}[!t]
\centering
\includegraphics[width=\linewidth]{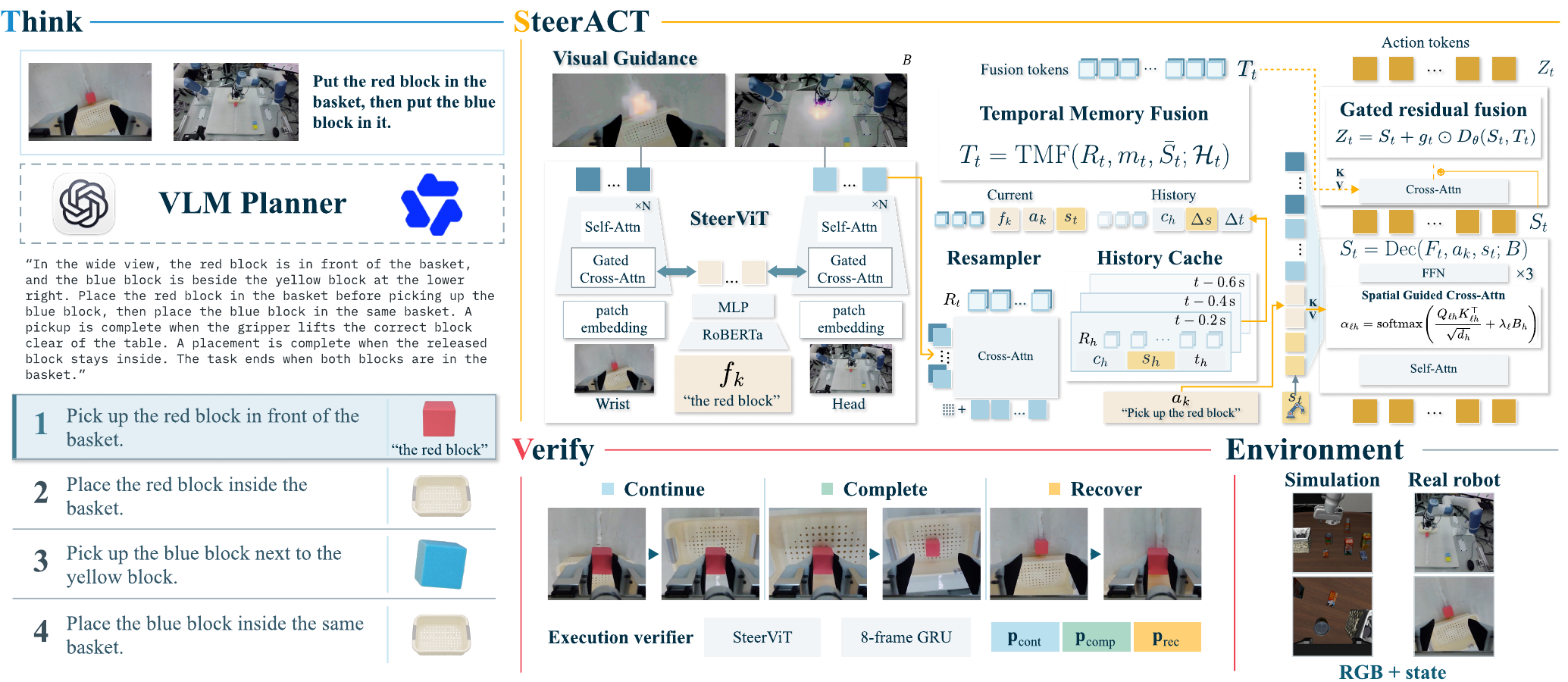}
\caption{\textbf{TSV overview.} Think plans $(a_k,f_k)$ stages, SteerACT predicts action chunks, and Verify drives transitions (Continue: blue, Complete: green, Recover: yellow). Colors mark overhead/wrist vision (light/dark blue; solid: dense patches, outlined: anchors, paler: older), action (amber), state (pale yellow), and language (cream); tinted labels denote broadcast conditions.}
\label{fig:method}
\compactfloatend
\end{figure*}

Human manipulation offers a natural blueprint. Rather than replanning at every motor step, humans form a task plan upfront, execute one subtask at a time with smooth transitions, and replan only when progress stalls or a failure occurs. Within each stage, visual attention focuses selectively on the active target rather than the entire scene---object during grasping, destination during placement---while short-term memory tracks motion and feedback detects completion or failure. Inspired by this blueprint, we hypothesize that factoring planning, visual grounding, and closed-loop control across two timescales mitigates this entanglement: keeping a frozen VLM outside the loop preserves reasoning while separating action intent from visual focus, explicit spatial guidance paired with compact temporal memory curbs shortcut overfitting without sacrificing reactivity, and a shared-feature verifier drives transitions so replanning runs strictly on demand.

To test this hypothesis, we propose \textbf{Think, SteerACT, and Verify (TSV)} (Fig.~\ref{fig:method}). \textbf{Think} decomposes goals into explicit instruction--focus subtasks and runs on demand only for review or replanning; \textbf{SteerACT} steers a frozen visual encoder toward the active target and fuses anchored temporal memory for real-time action chunking; and \textbf{Verify} runs asynchronously on the same features to drive transitions, trigger recovery, and flush stale chunks.

Our contributions are threefold: (i) \textbf{TSV}, a dual-timescale framework pairing on-demand planning with asynchronous SteerACT and Verify; (ii) \textbf{SteerACT}, a real-time visuomotor policy (16.6\,ms/call) combining frozen-backbone spatial bias with intent-aligned anchored memory; and (iii) \textbf{evaluation} across 7,050 simulation and 480 real-robot trials (71.7\% overall), where our 470M-parameter policy outperforms larger pretrained VLAs and WAMs in counterfactual grounding, stage-order generalization, and real-robot dynamic manipulation.

\section{Related Work}
\textbf{Hierarchical robot systems.}
Hierarchical methods coordinate subtasks via skill policies, closed-loop replanning, external trackers, or VLM/WAM progress monitors~\citep{ichter2023saycan,liang2023code,huang2023voxposer,huang2022inner,sinha2024aesop,mei2026hint,cao2026law}, but often rely on separate perception modules, periodic queries, or heavy backbones. In contrast, TSV invokes planning only on demand and shares one frozen visual representation between policy and verifier.

\textbf{Robot foundation models.}
Vision--language--action and world action models benefit from large-scale pretraining~\citep{brohan2023rt2,kim2024openvla,pi2025pi05,yuan2026fastwam}, with extensions adding visual guidance~\citep{xiao2026avavla,xu2026futurefocusvla,affordance2026}, dynamic awareness~\citep{xie2026dynamicvla}, or video memory~\citep{yin2026simplememvla}. Yet end-to-end scaling alone does not guarantee target grounding under distractors or counterfactual shifts, and dense multi-frame context often degrades real-time responsiveness~\citep{black2025rtc}. Meanwhile, lightweight chunked policies~\citep{zhao2023act,chi2023diffusion,xie2026turbovla} lack explicit grounding and cross-chunk history. Instead, SteerACT adapts a frozen steerable encoder~\citep{ruthardt2026steervit} for target-guided spatial attention and gated anchored memory.

\section{Method}
\label{sec:method}
\input{method.tex}
\begin{table*}[!t]
\begingroup\input{tables/simulation.tex}\par\endgroup
\compactfloatend
\end{table*}
\input{experiments.tex}
\raggedbottom
\balance
\bibliographystyle{plainnat}
\begingroup
\small
\setlength{\bibsep}{2.4pt}
\interlinepenalty=10000
\bibliography{references}
\endgroup
\end{document}

%% file: table_style.tex
\definecolor{TableSlate}{HTML}{39566F}
\definecolor{TableTeal}{HTML}{26796F}
\colorlet{TableHeader}{TableSlate!9}
\colorlet{TableOurs}{TableTeal!13}
\colorlet{TableRule}{TableSlate!65!black}
\newcommand{\cfsep}{\kern0.10em\textcolor{TableSlate}{\textbf{/}}\kern0.10em}
\newcommand{\bestscore}[1]{\textbf{#1}}

%% file: method.tex
\subsection{System Overview}
We consider long-horizon manipulation specified by goal $G$, with observations $o_t=(I_t^{1:V},s_t)$ comprising $V=2$ RGB views (overhead and wrist) and an 8-D proprioceptive state $s_t$ (end-effector position, orientation, and two gripper-finger positions). Accordingly, TSV decomposes execution across two timescales (Fig.~\ref{fig:method}): outside the control loop, slow System~2 \textbf{Think} generates explicit subtask stages separating \emph{what to do} ($a_k$) from \emph{where to look} ($f_k$); at control rate, System~1 \textbf{SteerACT} and \textbf{Verify} share one $f_k$-steered frozen visual encoder for action chunking and execution monitoring.

\subsection{Think: Explicit Instruction--Focus Plans}
\label{sec:subtask_harness}
Given $G$ and $o_0$, a VLM generates a subtask plan $\mathcal P=(p_1,\ldots,p_M)$, where stage $p_k$ pairs action instruction $a_k$ with visual focus $f_k$. The scheduler advances to the next stage upon completion and uses a recovery route $r(k)$ when one is available. Crucially, separating $a_k$ from $f_k$ prevents attention from leaking onto reference objects in multi-object instructions: in Fig.~\ref{fig:method} (Stage~3, \emph{``Pick up the blue block next to the yellow block''}), $a_k$ preserves spatial context for control while $f_k$ (\emph{``the blue block''}) keeps visual grounding focused strictly on the target. At runtime, each stage $(a_k,f_k)$ remains active until Verify confirms a transition; when triggered on the robot, recovery retries the current grasp or returns from placement to the preceding grasp.

\subsection{SteerACT: Focus-Steered Action Generation}
\subsubsection{Language-steered visual representation}
SteerViT~\citep{ruthardt2026steervit} grounds $f_k$ in both $336\times336$ views: normalized RoBERTa~\citep{liu2019roberta} focus embeddings pass through a connector to provide keys and values for gated cross-attention in DINOv2 ViT-B/14~\citep{oquab2024dinov2}, yielding 576 patch features (768-D) per view. A trainable residual projection and view embeddings map patches to dense tokens $F_t^v\in\mathbb R^{576\times256}$ ($F_t\in\mathbb R^{1152\times256}$ across views), while a linear localization head predicts per-patch logits for attention guidance. Separately, frozen RoBERTa encodes $a_k$ via a linear projection to 256-D (bypassing the focus connector), and normalized $s_t$ maps via an MLP to two state tokens. Once adapted on focus masks, SteerViT stays frozen during policy and verifier training to preserve pretrained cross-object grounding. This also enables retraining-free action transfer to unseen target instances by adapting only SteerViT's lightweight perception modules on new masks.

\subsubsection{Spatially guided action decoding}
Given these frozen features, SteerACT first decodes spatial action features from current observations before consulting history. Following ACT's action-chunk formulation~\citep{zhao2023act}, twelve learned action queries ($H=12$) pass through three pre-norm Transformer decoder layers (256-D, eight heads) over the 1,152 visual tokens $F_t$, action-text tokens, and two state tokens, yielding $S_t=\operatorname{Dec}(F_t,a_k,s_t;B)\in\mathbb R^{12\times256}$.

To direct queries toward $f_k$ without hard-masking context, per-view localization logits are softmax-normalized at temperature $\tau$, smoothed with a uniform mixture $\epsilon$ to form $p$, and mapped to a bounded log-prior $B=\operatorname{clip}(\log(Np),-b_{\max},b_{\max})$ over the $N$ patches. Four of eight cross-attention heads add $B_h$ to the visual attention logits:
\begin{equation}
\alpha_{\ell h}=\operatorname{softmax}
\left(\frac{Q_{\ell h}K_{\ell h}^{\top}}{\sqrt{d_h}}+\lambda_\ell B_h\right),
\label{eq:attention}
\end{equation}
with layer strengths $\lambda=(0.5,1,1)$. Meanwhile, the remaining heads, text, and state tokens receive zero bias, retaining scene and proprioceptive context alongside target features.

\begin{figure}[!t]
\centering
\includegraphics[width=\linewidth]{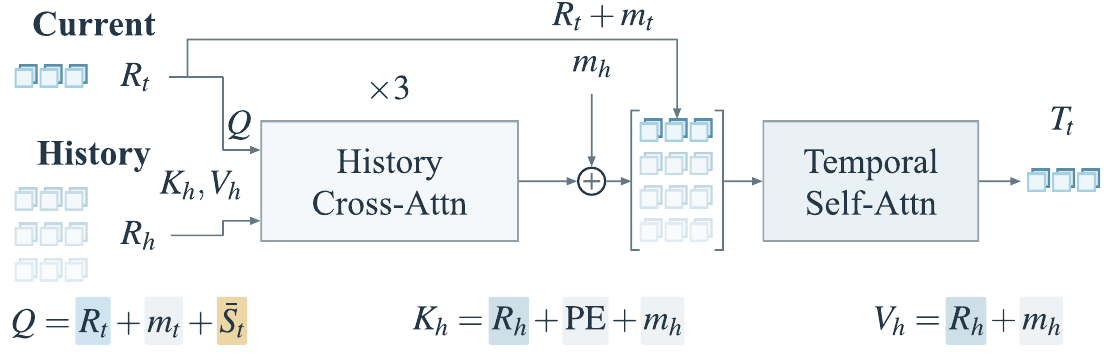}
\caption{\textbf{Temporal memory fusion.} Current $R_t+m_t$ appears above three progressively older aligned histories (paler: older) inside brackets denoting temporal concatenation; self-attention retains the current slot $T_t$. $\oplus$ denotes element-wise broadcast addition of conditions $m_t,m_h$.}
\label{fig:method_details}
\label{fig:temporal_memory}
\compactfloatend
\end{figure}

\subsubsection{Temporal memory fusion and gated readout}
Single-frame observations lack velocity and contact history, yet feeding multi-frame tokens directly into the spatial decoder may hurt grounding precision. Instead, we resample frames onto spatial anchors, align cached histories to current intent $S_t$, and fuse temporal context via a late gated residual (Fig.~\ref{fig:temporal_memory}).

\textbf{Anchor resampling and conditioned cache.}
Inspired by Perceiver resampling~\citep{alayrac2022flamingo}, sixteen learned queries on fixed $4\times4$ sinusoidal anchors cross-attend to each view's $24\times24$ patches under a clipped Gaussian distance bias (shared across views and time). This compresses each view $36\times$ to $R_t^v\in\mathbb R^{16\times256}$ while preserving coarse 2D layout for fast cross-frame matching. At runtime, the policy caches $R_h$, base context $c_h$ (summed projections of $f_h,a_h$, and $s_h$), raw state, and timestamp (up to 64 records over $2\,\mathrm{s}$), retrieving up to three records near $0.2, 0.4$, and $0.6\,\mathrm{s}$ with missing slots masked. Condition $m_h$ combines $c_h$ with MLP encodings of relative state $\Delta s$ (pose and finger deltas) and elapsed time $\Delta t/T_{\rm cache}$ ($T_{\rm cache}=2\,\mathrm{s}$) via layer normalization, while $m_t$ zeroes $\Delta s$ and $\Delta t$. Consequently, caching $(R_h,c_h)$ preserves context across stage changes without re-encoding RGB frames.

\textbf{Intent-aligned temporal fusion.}
Normalized $S_t$ is mean-pooled and projected to $\bar S_t\in\mathbb R^{256}$ to condition retrieval on current motor intent. Each historical slot and view applies shared pre-norm cross-attention/FFN updates, masking invalid tokens and appending a learned null key with zero value:
\begin{equation}
Q=R_t+m_t+\bar S_t,\qquad V_h=R_h+m_h,
\label{eq:history_read}
\end{equation}
broadcasting conditions over views and anchors, adding anchor encodings $K_h=V_h+\mathrm{PE}$, and re-adding $m_h$ after the FFN residual. Per view--anchor slot, we concatenate aligned histories chronologically with $R_t+m_t$ through a one-layer, four-head temporal Transformer, retaining the current slot $T_t=\operatorname{TMF}(R_t,m_t,\bar S_t;\mathcal H_t)\in\mathbb R^{32\times256}$. Readout $D_\theta$ then queries normalized $T_t$ from normalized $S_t$:
\begin{equation}
Z_t=S_t+g_t\odot D_\theta(S_t,T_t),
\label{eq:history}
\end{equation}
with per-query sigmoid gates $g_t$ from normalized $S_t$ and mean-pooled $T_t$ (initialized to 0.1; zeroed without history). Finally, a shared $\tanh$ MLP maps $Z_t$ to 7-D action chunks $\hat A_t\in\mathbb R^{H\times 7}$.

\begin{figure}[!t]
\centering
\includegraphics[width=\linewidth]{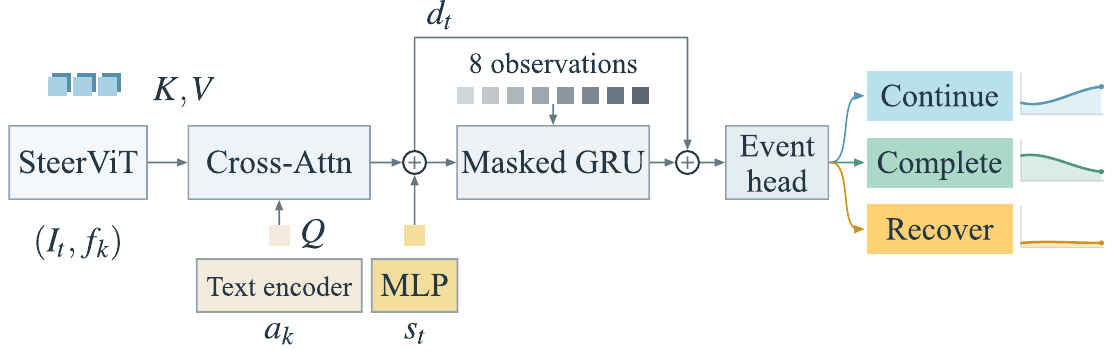}
\caption{\textbf{Execution verifier.} Visual, language, and proprioceptive/action features form descriptors $d_t$ over an eight-frame window (gray). Current $d_t$ is added residually to the masked GRU before the shared event head; curves show schematic probability traces (dots: current step).}
\label{fig:verifier}
\compactfloatend
\end{figure}
\subsection{Verify: Shared-Representation Event Monitoring}
Verify runs continuously in real time against live environment observations, reusing the same frozen SteerViT checkpoint and active focus $f_k$ on an independent observation stream (Fig.~\ref{fig:verifier}). Per-view global tokens and $6\times6$ pooled grids yield 74 visual tokens, projected to width 128 with view/spatial embeddings. Next, a pooled $a_k$ query attends to these visual tokens via two four-head cross-attention/FFN blocks, summed with an MLP encoding of 16-D proprioceptive/action features (relative pose, deltas, finger state, prior gripper command, and stage step) to form $d_t\in\mathbb R^{128}$. Over time, a masked GRU aggregates $L$ frames from the current stage ($L=8$, offsets $\{-19,-15,-11,-7,-3,-2,-1,0\}$); its projected state is added residually to $d_t$ before a shared linear-softmax head outputs $(p_{\rm cont},p_{\rm comp},p_{\rm rec})$.

In real-robot automatic mode, state machine $\Gamma$ counts consecutive observations after at least three actions in the current stage, requiring top probability $\ge 0.5$: \textsc{Complete} requires three consecutive detections, whereas \textsc{Recover} requires five and a valid recovery route. Simulation uses the confirmation settings in Sec.~\ref{sec:simulation_setup}, with benchmark-defined success.

\input{system_algorithm.tex}
\vspace{-6pt}

\subsection{Real-Time Interruptible Execution}
\label{sec:chunk_scheduling}
SteerACT predicts $H=12$ actions per call; Algorithm~\ref{alg:tsv} summarizes real-robot automatic mode, enabling motion only after plan validation.

\textbf{Stage execution.}
\textsc{ExecuteStage} interleaves verification and chunk prediction for the active $(a_k,f_k)$ until Verify confirms a transition $d$, with each policy request counting toward a shared budget. Specifically, the scheduler accepts chunks only for the active stage ID, discards actions already executed since capture, prefetches based on recent latency, and holds the current pose if the queue empties. Upon a transition, it advances the stage ID, flushes stale actions, and resets verifier history and $\Gamma$ while retaining policy history. Execution halts on a stop request or once the step budget expires and queued actions drain (unless the final stage completes).

\textbf{Whole-task review.}
After the final stage, \textsc{ReviewGoal} halts the robot, captures fresh views once idle, and invokes Think to check $G$ using these views and both plans. Think then confirms success, leaves the robot idle if uncertain, or returns \textsc{Retry} with a remaining-stage plan. On \textsc{Retry}, TSV clears both histories and resumes from fresh observations within the remaining budget unless stopped.

\subsection{Decoupled Training Objectives}
\label{sec:training_objectives}
We train TSV in two decoupled stages without training the Think VLM. First, with DINOv2 and RoBERTa fixed, we adapt SteerViT's connector, gated cross-attention, and localization head via $\mathcal L_{\rm vis}=-\sum_i y_i\log q_i$, where $y_i$ is normalized visible-mask patch coverage for $f_k$ and $q_i$ is its softmax localization probability. Second, adapted SteerViT is completely frozen while the downstream token projections, resampler, temporal fusion, decoder, and shared action MLP train jointly:
\begin{equation}
\mathcal L_{\rm policy}=\mathcal L_1(\hat A_t,A_t^*)+\lambda_{\rm sp}\,\mathcal L_1(\hat A_t^{\rm sp},A_t^*),
\label{eq:policy_loss}
\end{equation}
with $\lambda_{\rm sp}=0.25$, decoding $\hat A_t$ from $Z_t$ and spatial prediction $\hat A_t^{\rm sp}$ from $S_t$ over valid stage-masked coordinates. Crucially, supervising $\hat A_t^{\rm sp}$ keeps $S_t$ a standalone controller so temporal fusion learns a residual correction, while Verify trains separately on frozen features via cross-entropy.

%% file: system_algorithm.tex
\begin{algorithm}[!ht]
\caption{TSV execution on the real robot}
\label{alg:tsv}
\footnotesize
\begin{algorithmic}[1]
\algtext*{EndWhile}
\algtext*{EndLoop}
\State $\mathcal P_0\gets\Call{Think}{G,o_0}$, $\mathcal P\gets\mathcal P_0$
\Loop
  \State $k\gets 1$
  \While{$k\le |\mathcal P|$}
    \State $d\gets\Call{ExecuteStage}{\mathcal P[k]}$ \Comment{SteerACT and Verify}
    \State $k\gets r(k)$ on \textsc{Recover}, $k\gets k+1$ on \textsc{Complete}
  \EndWhile
  \State $(z,\mathcal P')\gets\Call{ReviewGoal}{G,\mathcal P_0,\mathcal P}$
  \State \textbf{Stop} unless $z=\textsc{Retry}$ and budget remains
  \State $\mathcal P\gets\mathcal P'$ and reset both histories
\EndLoop
\end{algorithmic}
\end{algorithm}

%% file: tables/simulation.tex
\centering
\captionof{table}{\textbf{Simulation benchmark comparison} (\%, $\uparrow$). Four-suite success means on LIBERO and Dynamic; faithful counterfactual Success F\cfsep Grounding F across five LIBERO-CF suites. Bold indicates the highest value for each metric.}
\label{tab:simulation}
\label{tab:main_simulation}
\label{tab:libero}
\label{tab:cf}
\label{tab:dynamic}
\begingroup
\footnotesize
\setlength{\tabcolsep}{2.2pt}
\renewcommand{\arraystretch}{1.18}
\arrayrulecolor{TableRule}
\newcommand{\simcf}[2]{\mbox{\cfcell{#1}{#2}}}
\begin{tabularx}{\textwidth}{@{}ccc
  >{\hsize=0.76\hsize\linewidth=\hsize\centering\arraybackslash}X
  *{6}{>{\hsize=1.08\hsize\linewidth=\hsize\centering\arraybackslash}X}
  >{\hsize=0.76\hsize\linewidth=\hsize\centering\arraybackslash}X@{}}
\toprule
\rowcolor{TableHeader}
& & & \textbf{LIBERO} & \multicolumn{6}{c}{\textbf{LIBERO-CF: Success F\cfsep Grounding F}} & \textbf{Dynamic} \\
\rowcolor{TableHeader}
\multirow{-2}{*}{\textbf{Method}} &
\multirow{-2}{*}{\shortstack{\textbf{Policy}\\\textbf{params}}} &
\multirow{-2}{*}{\textbf{RGB (px)}} &
Mean & Spatial & Object & Long & OOD & Focused & Mean & Mean \\
\midrule
$\pi_{0.5}$~\citep{pi2025pi05} & 3.3B & $224\times224$ & 96.55 & \simcf{25.33}{39.87} & \simcf{4.60}{12.20} & \simcf{23.00}{56.20} & \simcf{6.80}{20.40} & \simcf{56.67}{69.73} & \simcf{23.28}{39.68} & \bestscore{56.89} \\
TurboVLA~\citep{xie2026turbovla} & 200M & $256\times256$ & 97.20 & \simcf{0.93}{9.20} & \simcf{0.00}{3.00} & \simcf{6.60}{38.20} & \simcf{0.00}{7.47} & \simcf{21.33}{62.40} & \simcf{5.77}{24.05} & 34.72 \\
Fast-WAM~\citep{yuan2026fastwam} & 6B & $224\times224$ & 96.40 & \simcf{21.87}{53.73} & \simcf{0.00}{2.80} & \simcf{6.00}{44.40} & \simcf{0.80}{4.80} & \simcf{45.87}{82.27} & \simcf{14.91}{37.60} & 31.67 \\
SimpleMemVLA~\citep{yin2026simplememvla} & 6.34B & $256\times256$ & 97.80 & \simcf{35.60}{81.87} & \simcf{0.00}{8.60} & \simcf{17.60}{68.40} & \simcf{0.00}{24.53} & \simcf{45.60}{91.20} & \simcf{19.76}{54.92} & 8.78 \\
LAW-Fast-WAM$^{\dagger}$~\citep{cao2026law} & 6B & $224\times224$ & 97.15 & \simcf{23.87}{51.73} & \simcf{0.00}{1.80} & \simcf{19.40}{59.40} & \simcf{0.00}{3.73} & \simcf{47.73}{84.27} & \simcf{18.20}{40.19} & 5.33 \\
\midrule
\rowcolor{TableOurs}
\textbf{TSV (ours)} & 470M & $336\times336$ & \bestscore{98.70} & \simcf{\bestscore{49.60}}{\bestscore{85.60}} & \simcf{\bestscore{68.00}}{\bestscore{94.20}} & \simcf{\bestscore{47.40}}{\bestscore{95.80}} & \simcf{\bestscore{8.93}}{\bestscore{50.80}} & \simcf{\bestscore{66.40}}{\bestscore{100.00}} & \simcf{\bestscore{48.07}}{\bestscore{85.28}} & 52.28 \\
\bottomrule
    \end{tabularx}
\par\vspace{2pt}
\raggedright
$\pi_{0.5}$, TurboVLA, Fast-WAM, and SimpleMemVLA are evaluated locally using official weights, alongside TSV (Sec.~\ref{sec:simulation_setup}); $^{\dagger}$LAW-Fast-WAM reports an author-supplied aggregate rather than a local rerun. Approximate policy counts exclude planners and verifiers; LAW reports the Fast-WAM base without MoTE experts. RGB is per view ($336\times336$ matches DINOv2-B/14's $24\times24$ grid).
\par
\endgroup

%% file: experiments.tex
\section{Experiments}
\label{sec:experiments}
We evaluate standard task execution (LIBERO), counterfactual instruction following (LIBERO-CF), and dynamic target tracking (LIBERO-Dynamic), followed by eight capability probes on real-robot Task~A (Tables~\ref{tab:simulation}--\ref{tab:real_results}).

\subsection{Simulation Setup}
\label{sec:simulation_setup}
\textbf{Datasets and training.}
Policy training uses all 2,000 demonstrations across 40 LIBERO tasks~\citep{liu2023libero} ($\sim$337k frames, zero dynamic trajectories), pairing $o_{t-1}$ with $A_t^*$ under stage $(a_k,f_k)$ labels. We train for 10 epochs (26.3k steps, batch 128, FP32, AdamW at $10^{-4}$ with 1,000-step warm-up, cosine decay to $10^{-5}$, EMA 0.999) and evaluate directly via online rollouts. To isolate System~1 grounding and control without VLM variance, simulation uses fixed stage plans while baselines receive full instructions (online Think planning is evaluated on the real robot, Sec.~\ref{sec:physical}). SteerViT focus adaptation transfers object-level perception to control using $\sim$2.4M image--mask pairs from 130 standard and 14 CF-OOD tasks (80/10/10\% split). The CF verifier learns failure recognition from standard supervision plus benchmark rollouts ($\sim$3.9k records across 105 task keys, grouped by source and state). Accordingly, LIBERO-CF reflects perception-adapted grounding, not zero-shot OOD generalization.

\begin{table}[!t]
\input{tables/simulation_ablations.tex}
\compactfloatend
\end{table}

\begin{table*}[!t]
\begingroup\centering
\includegraphics[width=\linewidth]{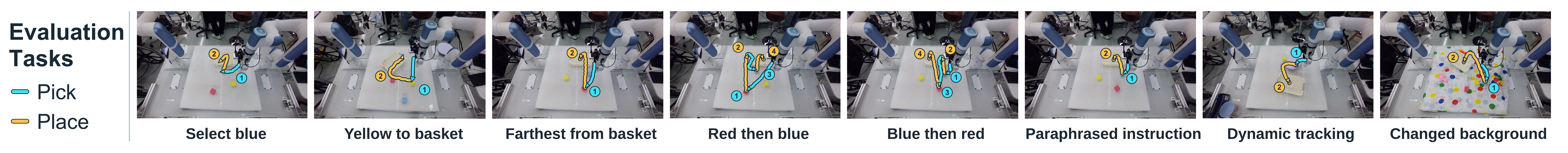}
\captionof{figure}{\textbf{Real-robot capability probes on Task A.} Arrows mark grasp (blue) and place (yellow) stages; numbers indicate order.}
\label{fig:real_robot_evaluation_tasks}
\par\endgroup
\vspace{-3pt}
\input{tables/real_robot.tex}
\compactfloatend
\end{table*}

\textbf{Benchmarks and execution.}
LIBERO runs 2,000 trials (50/task) and our LIBERO-CF evaluation~\citep{fang2026liberocf} runs 3,250 trials across the four main suites and CF-Focused (unweighted suite means), both pausing physics during synchronous $K=12$ inference. In contrast, Dynamic~\citep{ren2026liberodynamic} evaluates 1,800 conditions (40 tasks $\times$ 3 motions $\times$ 5 trajectories $\times$ 3 speeds) at 20\,Hz, advancing physics continuously under calibrated asynchronous queues ($K=6$ for TSV; $K=6/6/8/16$ for $\pi_{0.5}$/TurboVLA/Fast-WAM/SimpleMemVLA). Across LIBERO, Verify requires one \textsc{Complete} or three consecutive \textsc{Recover} confirmations at 0.5 (0.65 for Dynamic).

\subsection{Simulation Results and Ablations}
\label{sec:simulation_ablations}
\textbf{Main comparison.}
Table~\ref{tab:simulation} shows high standard LIBERO success across all methods, with larger differences on CF and Dynamic. TSV leads on CF Success F and Grounding F, though differing adaptation data limit strict architectural attribution. However, OOD completion still lags grounding, suggesting that localization alone is insufficient for execution on novel geometries. Meanwhile, TSV trails only $\pi_{0.5}$ on Dynamic, and on a Hygon BW1000\_H DCU, policy (36.08\,ms) and verifier (29.20\,ms) calls overlap rather than sum.

\textbf{Ablations.}
Table~\ref{tab:simulation_ablations} reports single-run 10-epoch EMA checkpoints with shared verifiers. First, removing spatial bias leaves standard LIBERO success largely intact but reduces CF and Dynamic performance; conversely, adding temporal history improves both over an earlier no-history checkpoint (separate training run). Among fusion variants, joint-history CA (A) marginally improves Dynamic at the expense of CF; SA-only (B) and serial CA (C) reduce both, with C also sharply degrading standard LIBERO success. Early fusion (D) and dense history (E) likewise underperform: D removes the spatial auxiliary loss, while E removes resampling and $\sim$0.53M parameters. Finally, removing anchor priors (F) or intent conditioning (G, H) degrades CF and Dynamic.

\subsection{Real-Robot Evaluation on Task A}
\label{sec:physical}
\begingroup
\addtolength{\intextsep}{-6pt}
\begin{wrapfigure}[11]{R}{0.33\columnwidth}
\centering
\includegraphics[width=\linewidth]{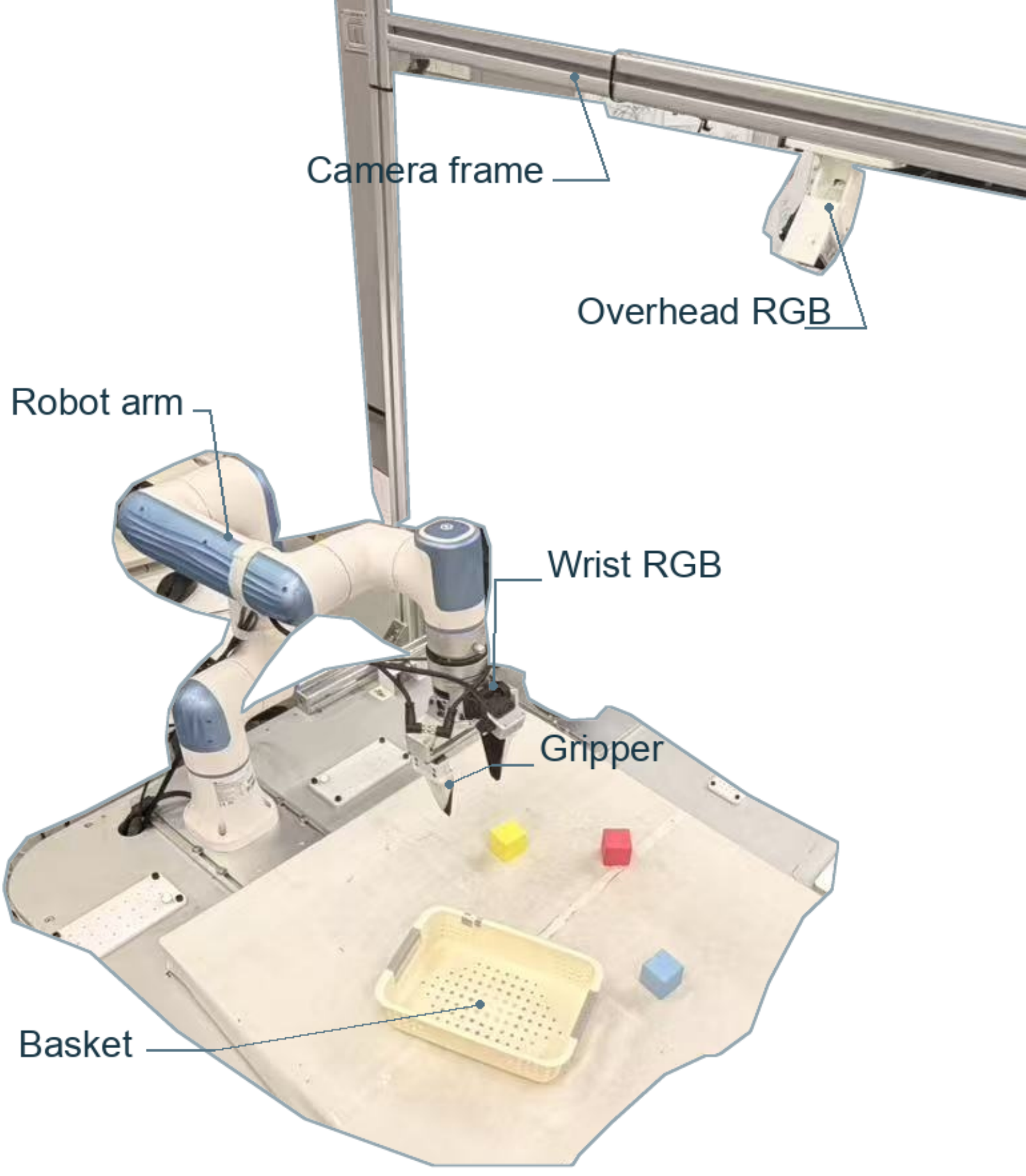}
\caption{\textbf{Physical setup.}}
\label{fig:real_setup}
\end{wrapfigure}
\textbf{Setup and evaluation probes.}
All methods train on 450 shared demonstrations (SAM focus masks) on a 6-DoF DOBOT arm (95\,mm gripper; overhead/wrist $1280\times800$ RGB at 30\,Hz, Fig.~\ref{fig:real_setup}): 150 red-to-basket, 150 blue-to-basket, and 150 red-then-blue transfers. The yellow block appears only as a distractor; blue-then-red is never demonstrated. Probe 7 tracks and places a moving red block. Commands run at 30\,Hz scheduled (28--30\,Hz measured). Think uses GPT 6.1-sol (medium); LAW pairs with Fast-WAM and HINT uses a PaliGemma $\pi_{0.5}$ base. Each method runs three 20-trial rounds across eight probes (480 trials; Fig.~\ref{fig:real_robot_evaluation_tasks}, Table~\ref{tab:real_results}).

\textbf{Results.}
Without VLA or video-generation pretraining, TSV reaches 71.7\% overall and leads seven of eight probes (Table~\ref{tab:real_results}), outperforming hierarchical VLM/WAM baselines (HINT 26.7\%, LAW 25.6\%). It maintains accuracy under reversed orders, paraphrases, and relational targets. Notably, $\pi_{0.5}$'s partial scores on \emph{Farthest from basket} (45.0\%) and \emph{Paraphrased instruction} (56.7\%) largely reflect repeatedly grasping a fixed object rather than following instructions, whereas TSV actively localizes the target (88.3\%, 81.7\%). Furthermore, TSV transfers frozen SteerViT grounding to grasp the unseen yellow distractor at 73.3\% (vs.\ 0.0--1.7\% for other non-$\pi_{0.5}$ baselines; $\pi_{0.5}$ reaches 81.7\%). By steering attention toward the target rather than background clutter, TSV also remains effective under background shifts (33.3\% vs.\ $\pi_{0.5}$'s 16.7\%) and moving targets (35.0\%), though both remain challenging. At $336\times336$, SteerACT takes 16.6\,ms per call---1.4$\times$, 11.5$\times$, and 34$\times$ lower latency than TurboVLA (23.6\,ms), $\pi_{0.5}$, and Fast-WAM.

\par\endgroup

\vspace{-4pt}
\section{Discussion and Future Work}
Our results support TSV's decoupled hypothesis across LIBERO-CF, LIBERO-Dynamic, and Task~A---preserving VLM planning while reusing one lightweight policy across targets, stage orders, and layouts---while exposing boundaries under novel geometries, dynamic tracking, and background shifts. Next, we will evaluate open-weight planners (e.g., Qwen) and extend hardware tests to three longer-horizon tasks---arranging digits, stamping and filing documents, and packing multi-order bags---probing verification and replanning without losing completed work. Broadly, we envision decoupled, intent-steered robot systems that pair continually advancing foundation models with reusable real-time motor skills.

%% file: tables/simulation_ablations.tex
\centering
\captionof{table}{\textbf{Simulation ablations} (suite-mean \%, $\uparrow$; CF uses Success F). Column maxima are bold.}
\label{tab:simulation_ablations}
\begingroup
\footnotesize
\setlength{\tabcolsep}{3pt}
\renewcommand{\arraystretch}{1.15}
\arrayrulecolor{TableRule}
\begin{tabularx}{\linewidth}{@{}>{\raggedright\arraybackslash}X*{3}{>{\centering\arraybackslash}p{0.125\linewidth}}@{}}
\toprule
\rowcolor{TableHeader}
\textbf{Variant} & \textbf{LIBERO} & \textbf{CF} & \textbf{Dynamic} \\
\midrule
\rowcolor{TableOurs}
\textbf{Full model} & 98.70 & \bestscore{48.07} & 52.28 \\
\midrule
\textit{Component comparisons} & & & \\
w/o spatial attention bias & 98.55 & 31.37 & 48.11 \\
w/o policy history (prior) & 98.10 & 41.01 & 42.50 \\
\midrule
\textit{History architecture comparisons} & & & \\
\textbf{A.} Joint-history CA & 97.80 & 44.99 & \bestscore{52.44} \\
\textbf{B.} Temporal SA & 98.00 & 43.15 & 51.33 \\
\textbf{C.} Serial-history CA & 66.65 & 30.35 & 50.28 \\
\textbf{D.} Early history fusion & 98.00 & 31.95 & 44.06 \\
\textbf{E.} Dense history tokens & 98.20 & 43.64 & 49.83 \\
\midrule
\textit{History priors and conditioning} & & & \\
\textbf{F.} w/o history spatial priors & 98.20 & 42.88 & 47.33 \\
\textbf{G.} w/o CA $S_t$ conditioning & 98.55 & 45.65 & 51.00 \\
\textbf{H.} Extra $S_t$ in SA Q & \bestscore{99.10} & 46.19 & 49.22 \\
\bottomrule
\end{tabularx}
\par\vspace{2pt}
\raggedright
CA/SA: cross-/self-attention; $S_t$: spatial action features (variants A--H in Sec.~\ref{sec:simulation_ablations}).
\par
\endgroup

%% file: tables/real_robot.tex
\begingroup
\centering
\captionof{table}{\textbf{Real-robot evaluation on Task A.} Success (\%$_{\pm\mathrm{SD}}$) over three 20-trial rounds at unseen placements. Overall averages all eight probes equally. Bold marks the highest mean success and lowest chunk latency.}
\label{tab:real_results}
\footnotesize
\newcommand{\realstat}[2]{#1\ensuremath{_{\pm #2}}}
\newcommand{\realheader}[1]{\ensuremath{\vcenter{\hbox{\bfseries\shortstack[c]{#1}}}}}
\setlength{\tabcolsep}{1.1pt}
\renewcommand{\arraystretch}{1.22}
\arrayrulecolor{TableRule}
\begin{tabularx}{\textwidth}{@{}cc
  >{\centering\arraybackslash}X cc
  *{2}{>{\centering\arraybackslash}X} c
  >{\centering\arraybackslash}X c
  >{\centering\arraybackslash}X c@{}}
\toprule
\rowcolor{TableHeader}
\realheader{Method} & \realheader{Pretrained}
& \realheader{Select\\blue} & \realheader{Yellow to\\basket}
& \realheader{Farthest\\from basket} & \realheader{Red then\\blue}
& \realheader{Blue then\\red} & \realheader{Paraphrased\\instruction}
& \realheader{Dynamic\\tracking} & \realheader{Changed\\background} & \realheader{Overall} & \realheader{Latency $\downarrow$\\ms (steps)} \\
\midrule
$\pi_{0.5}$~\citep{pi2025pi05} & Yes & \realstat{85.0}{5.0} & \realstat{\bestscore{81.7}}{7.6} & \realstat{45.0}{5.0} & \realstat{71.7}{7.6} & \realstat{0.0}{0.0} & \realstat{56.7}{17.6} & \realstat{0.0}{0.0} & \realstat{16.7}{7.6} & \realstat{44.6}{2.0} & 191.1\,(12) \\
TurboVLA~\citep{xie2026turbovla} & No & \realstat{30.0}{8.7} & \realstat{0.0}{0.0} & \realstat{0.0}{0.0} & \realstat{33.3}{2.9} & \realstat{0.0}{0.0} & \realstat{1.7}{2.9} & \realstat{5.0}{5.0} & \realstat{1.7}{2.9} & \realstat{9.0}{1.6} & 23.6\,(12) \\
AffordanceVLA~\citep{affordance2026} & Yes & \realstat{80.0}{5.0} & \realstat{0.0}{0.0} & \realstat{15.0}{5.0} & \realstat{78.3}{2.9} & \realstat{0.0}{0.0} & \realstat{50.0}{10.0} & \realstat{0.0}{0.0} & \realstat{8.3}{2.9} & \realstat{29.0}{1.9} & 189.8\,(12) \\
Fast-WAM~\citep{yuan2026fastwam} & Yes & \realstat{86.7}{15.3} & \realstat{0.0}{0.0} & \realstat{36.7}{11.5} & \realstat{23.3}{5.8} & \realstat{3.3}{2.9} & \realstat{1.7}{2.9} & \realstat{0.0}{0.0} & \realstat{1.7}{2.9} & \realstat{19.2}{2.0} & 571.6\,(4) \\
LAW~\citep{cao2026law} & Yes & \realstat{61.7}{7.6} & \realstat{0.0}{0.0} & \realstat{10.0}{5.0} & \realstat{41.7}{7.6} & \realstat{68.3}{7.6} & \realstat{23.3}{10.4} & \realstat{0.0}{0.0} & \realstat{0.0}{0.0} & \realstat{25.6}{2.3} & 1,833.8\,(24) \\
HINT~\citep{mei2026hint} & Yes & \realstat{91.7}{2.9} & \realstat{1.7}{2.9} & \realstat{10.0}{10.0} & \realstat{63.3}{5.8} & \realstat{0.0}{0.0} & \realstat{43.3}{15.3} & \realstat{0.0}{0.0} & \realstat{3.3}{5.8} & \realstat{26.7}{3.0} & 235.7\,(12) \\
\midrule
\rowcolor{TableOurs}
\textbf{TSV} & No & \realstat{\bestscore{95.0}}{5.0} & \realstat{73.3}{7.6} & \realstat{\bestscore{88.3}}{7.6} & \realstat{\bestscore{83.3}}{7.6} & \realstat{\bestscore{83.3}}{10.4} & \realstat{\bestscore{81.7}}{11.5} & \realstat{\bestscore{35.0}}{8.7} & \realstat{\bestscore{33.3}}{10.4} & \realstat{\bestscore{71.7}}{5.6} & \bestscore{16.6}\,(6) \\
\bottomrule
\end{tabularx}
\par\vspace{2pt}
\raggedright
\textit{Pretrained} denotes VLA or video-generation backbone initialization. Latency averages 100 warmed-up policy calls per final Task~A checkpoint, using deployment precision and caching on RTX~5090 (two GPUs for LAW). Parentheses give configured robot steps between policy updates. Timings exclude communication, HINT's VLM/SAM2, and TSV's Think/Verify. TSV uses one focus and LAW samples 32 candidates.
\par\endgroup

%% file: main.bbl
\begin{thebibliography}{28}
\providecommand{\natexlab}[1]{#1}
\providecommand{\url}[1]{\texttt{#1}}
\expandafter\ifx\csname urlstyle\endcsname\relax
  \providecommand{\doi}[1]{doi: #1}\else
  \providecommand{\doi}{doi: \begingroup \urlstyle{rm}\Url}\fi

\bibitem[Alayrac et~al.(2022)Alayrac, Donahue, Luc,
  et~al.]{alayrac2022flamingo}
Jean-Baptiste Alayrac, Jeff Donahue, Pauline Luc, et~al.
\newblock
  {\href{https://papers.nips.cc/paper_files/paper/2022/hash/960a172bc7fbf0177ccccbb411a7d800-Abstract-Conference.html}{Flamingo:
  a Visual Language Model for Few-Shot Learning}}.
\newblock In \emph{NeurIPS}, volume~35, pages 23716--23736, 2022.

\bibitem[Black et~al.(2025{\natexlab{a}})Black, Brown, Darpinian,
  et~al.]{pi2025pi05}
Kevin Black, Noah Brown, James Darpinian, et~al.
\newblock {\href{https://proceedings.mlr.press/v305/black25a.html}{$\pi_{0.5}$:
  a Vision-Language-Action Model with Open-World Generalization}}.
\newblock In \emph{CoRL}, volume 305, pages 17--40, 2025{\natexlab{a}}.

\bibitem[Black et~al.(2025{\natexlab{b}})Black, Galliker, and
  Levine]{black2025rtc}
Kevin Black, Manuel~Y. Galliker, and Sergey Levine.
\newblock
  {\href{https://papers.nips.cc/paper_files/paper/2025/hash/300ccb2187dedd4edcc07f7e76d8e553-Abstract-Conference.html}{Real-Time
  Execution of Action Chunking Flow Policies}}.
\newblock In \emph{NeurIPS}, volume~38, 2025{\natexlab{b}}.

\bibitem[Cao et~al.(2026)Cao, Tang, Zhang, et~al.]{cao2026law}
Jiajun Cao, Kai Tang, Bohua Zhang, et~al.
\newblock {\href{https://arxiv.org/abs/2610.23334}{LAW: Unifying Language,
  Action, and World Modeling for Agentic Physical Intelligence}}.
\newblock \emph{arXiv:2610.23334}, 2026.

\bibitem[Chi et~al.(2023)Chi, Feng, Du, Xu, Cousineau, Burchfiel, and
  Song]{chi2023diffusion}
Cheng Chi, Siyuan Feng, Yilun Du, Zhenjia Xu, Eric Cousineau, Benjamin C.~M.
  Burchfiel, and Shuran Song.
\newblock {\href{https://www.roboticsproceedings.org/rss19/p026.html}{Diffusion
  Policy: Visuomotor Policy Learning via Action Diffusion}}.
\newblock In \emph{Robotics: Science and Systems}, 2023.
\newblock \doi{10.15607/RSS.2023.XIX.026}.

\bibitem[Fang et~al.(2026)Fang, Feng, Jing, Liu, Yang, Wei, Szafir, and
  Ding]{fang2026liberocf}
Yu~Fang, Yuchun Feng, Dong Jing, Jiaqi Liu, Yue Yang, Zhenyu Wei, Daniel
  Szafir, and Mingyu Ding.
\newblock {\href{https://arxiv.org/abs/2602.17659}{When Vision Overrides
  Language: Evaluating and Mitigating Counterfactual Failures in VLAs}}.
\newblock In \emph{CoRL}, 2026.

\bibitem[Hancock et~al.(2026)Hancock, Wu, Zha, Russakovsky, and
  Majumdar]{hancock2026actions}
Asher Hancock, Xindi Wu, Lihan Zha, Olga Russakovsky, and Anirudha Majumdar.
\newblock
  {\href{https://proceedings.iclr.cc/paper_files/paper/2026/hash/7a0f8055c838df8e62329a76c7c6403d-Abstract-Conference.html}{Actions
  as Language: Fine-Tuning VLMs into VLAs Without Catastrophic Forgetting}}.
\newblock In \emph{ICLR}, 2026.

\bibitem[Huang et~al.(2023{\natexlab{a}})Huang, Wang, Zhang, Li, Wu, and
  Fei-Fei]{huang2023voxposer}
Wenlong Huang, Chen Wang, Ruohan Zhang, Yunzhu Li, Jiajun Wu, and Li~Fei-Fei.
\newblock {\href{https://proceedings.mlr.press/v229/huang23b.html}{VoxPoser:
  Composable 3D Value Maps for Robotic Manipulation with Language Models}}.
\newblock In \emph{CoRL}, volume 229, pages 540--562, 2023{\natexlab{a}}.

\bibitem[Huang et~al.(2023{\natexlab{b}})Huang, Xia, Xiao,
  et~al.]{huang2022inner}
Wenlong Huang, Fei Xia, Ted Xiao, et~al.
\newblock {\href{https://proceedings.mlr.press/v205/huang23c.html}{Inner
  Monologue: Embodied Reasoning through Planning with Language Models}}.
\newblock In \emph{CoRL}, volume 205, pages 1769--1782, 2023{\natexlab{b}}.

\bibitem[Ichter et~al.(2023)Ichter, Brohan, Chebotar, et~al.]{ichter2023saycan}
Brian Ichter, Anthony Brohan, Yevgen Chebotar, et~al.
\newblock {\href{https://proceedings.mlr.press/v205/ichter23a.html}{Do As I
  Can, Not As I Say: Grounding Language in Robotic Affordances}}.
\newblock In \emph{CoRL}, volume 205, pages 287--318, 2023.

\bibitem[Kim et~al.(2024)Kim, Pertsch, Karamcheti, et~al.]{kim2024openvla}
Moo~Jin Kim, Karl Pertsch, Siddharth Karamcheti, et~al.
\newblock {\href{https://proceedings.mlr.press/v270/kim25c.html}{OpenVLA: An
  Open-Source Vision-Language-Action Model}}.
\newblock In \emph{CoRL}, volume 270, pages 2679--2713, 2024.

\bibitem[Liang et~al.(2023)Liang, Huang, Xia, Xu, Hausman, Ichter, Florence,
  and Zeng]{liang2023code}
Jacky Liang, Wenlong Huang, Fei Xia, Peng Xu, Karol Hausman, Brian Ichter, Pete
  Florence, and Andy Zeng.
\newblock {\href{https://doi.org/10.1109/ICRA48891.2023.10160591}{Code as
  Policies: Language Model Programs for Embodied Control}}.
\newblock In \emph{IEEE ICRA}, pages 9493--9500, 2023.
\newblock \doi{10.1109/ICRA48891.2023.10160591}.

\bibitem[Liu et~al.(2023)Liu, Zhu, Gao, Feng, Liu, Zhu, and
  Stone]{liu2023libero}
Bo~Liu, Yifeng Zhu, Chongkai Gao, Yihao Feng, Qiang Liu, Yuke Zhu, and Peter
  Stone.
\newblock
  {\href{https://proceedings.neurips.cc/paper_files/paper/2023/hash/8c3c666820ea055a77726d66fc7d447f-Abstract-Datasets_and_Benchmarks.html}{LIBERO:
  Benchmarking Knowledge Transfer for Lifelong Robot Learning}}.
\newblock In \emph{NeurIPS}, volume~36, pages 44776--44791, 2023.

\bibitem[Liu et~al.(2019)Liu, Ott, Goyal, et~al.]{liu2019roberta}
Yinhan Liu, Myle Ott, Naman Goyal, et~al.
\newblock {\href{https://arxiv.org/abs/1907.11692}{RoBERTa: A Robustly
  Optimized BERT Pretraining Approach}}.
\newblock \emph{arXiv:1907.11692}, 2019.

\bibitem[Mei et~al.(2026)Mei, Xu, Jin, et~al.]{mei2026hint}
Mingyu Mei, Haojie Xu, Shihao Jin, et~al.
\newblock {\href{https://arxiv.org/abs/2609.02653}{HINT: Human-Intent Inception
  for Agentic Robot Manipulation}}.
\newblock \emph{arXiv:2609.02653}, 2026.

\bibitem[Oquab et~al.(2024)Oquab, Darcet, Moutakanni, et~al.]{oquab2024dinov2}
Maxime Oquab, Timoth{\'e}e Darcet, Th{\'e}o Moutakanni, et~al.
\newblock {\href{https://arxiv.org/abs/2304.07193}{DINOv2: Learning Robust
  Visual Features without Supervision}}.
\newblock \emph{Transactions on Machine Learning Research}, 2024.

\bibitem[Ren et~al.(2026)Ren, Sun, Liu, Chen, Jin, Zou, and
  Chen]{ren2026liberodynamic}
Shaojie Ren, Jingwen Sun, Zezhi Liu, Hongjin Chen, Xin Jin, Wei Zou, and Zhibo
  Chen.
\newblock {\href{https://arxiv.org/abs/2610.24579}{LIBERO-Dynamic: Benchmarking
  Robotic Manipulation in Dynamic Environments}}.
\newblock \emph{arXiv:2610.24579}, 2026.

\bibitem[Ruthardt et~al.(2026)Ruthardt, Gaur, Ramanan, Tapaswi, and
  Asano]{ruthardt2026steervit}
Jona Ruthardt, Manu Gaur, Deva Ramanan, Makarand Tapaswi, and Yuki~M. Asano.
\newblock {\href{https://doi.org/10.1007/978-3-032-37016-7_19}{Steerable Visual
  Representations}}.
\newblock In \emph{ECCV}, pages 357--374, 2026.
\newblock \doi{10.1007/978-3-032-37016-7_19}.

\bibitem[Sinha et~al.(2024)Sinha, Elhafsi, Agia, Foutter, Schmerling, and
  Pavone]{sinha2024aesop}
Rohan Sinha, Amine Elhafsi, Christopher Agia, Matt Foutter, Edward Schmerling,
  and Marco Pavone.
\newblock {\href{https://www.roboticsproceedings.org/rss20/p114.html}{Real-Time
  Anomaly Detection and Reactive Planning with Large Language Models}}.
\newblock In \emph{Robotics: Science and Systems}, 2024.
\newblock \doi{10.15607/RSS.2024.XX.114}.

\bibitem[Xiao et~al.(2026)Xiao, Li, Gao, et~al.]{xiao2026avavla}
Lei Xiao, Jifeng Li, Juntao Gao, et~al.
\newblock
  {\href{https://openaccess.thecvf.com/content/CVPR2026/html/Xiao_AVA-VLA_Improving_Vision-Language-Action_models_with_Active_Visual_Attention_CVPR_2026_paper.html}{AVA-VLA:
  Improving Vision-Language-Action models with Active Visual Attention}}.
\newblock In \emph{IEEE/CVF CVPR}, pages 13453--13463, 2026.

\bibitem[Xie et~al.(2026{\natexlab{a}})Xie, Wen, Zheng, Chen, Hong, Diao, and
  Liu]{xie2026dynamicvla}
Haozhe Xie, Beichen Wen, Jiarui Zheng, Zhaoxi Chen, Fangzhou Hong, Haiwen Diao,
  and Ziwei Liu.
\newblock {\href{https://arxiv.org/abs/2601.22153}{DynamicVLA: A
  Vision-Language-Action Model for Dynamic Object Manipulation}}.
\newblock In \emph{NeurIPS}, 2026{\natexlab{a}}.

\bibitem[Xie et~al.(2026{\natexlab{b}})Xie, Yao, Wu, Zhu, Liang, Bai, and
  Ding]{xie2026turbovla}
Hengyi Xie, Chenfei Yao, Xianjin Wu, Yingying Zhu, Dingkang Liang, Xiang Bai,
  and Han Ding.
\newblock {\href{https://arxiv.org/abs/2607.27205}{TurboVLA: Real-Time
  Vision-Language-Action Model at 32 Hz on an RTX 4090 with $<$1 GB VRAM}}.
\newblock \emph{arXiv:2607.27205}, 2026{\natexlab{b}}.

\bibitem[Xu et~al.(2026)Xu, Yu, and Li]{xu2026futurefocusvla}
Huixin Xu, Ziya Yu, and Peng Li.
\newblock {\href{https://arxiv.org/abs/2610.31423}{FocusVLA: Future-Intent
  Guided Dynamic View Routing for Vision-Language-Action Models}}.
\newblock In \emph{CoRL}, 2026.

\bibitem[Yin et~al.(2026)Yin, Xu, Yang, et~al.]{yin2026simplememvla}
Cheng Yin, Wang Xu, Junpeng Yang, et~al.
\newblock {\href{https://arxiv.org/abs/2609.05533}{SimpleMemVLA: A Simple but
  Effective Native-Video Memory for Vision-Language-Action Models}}.
\newblock \emph{arXiv:2609.05533}, 2026.

\bibitem[Yu et~al.(2026)Yu, You, Wang, et~al.]{affordance2026}
Qize Yu, Jiadi You, Yuran Wang, et~al.
\newblock {\href{https://arxiv.org/abs/2606.06155}{AffordanceVLA: A
  Vision-Language-Action Model Empowering Action Generation through
  Affordance-Aware Understanding}}.
\newblock \emph{arXiv:2606.06155}, 2026.

\bibitem[Yuan et~al.(2026)Yuan, Dong, Liu, and Zhao]{yuan2026fastwam}
Tianyuan Yuan, Zibin Dong, Yicheng Liu, and Hang Zhao.
\newblock {\href{https://arxiv.org/abs/2603.16666}{Fast-WAM: Do World Action
  Models Need Test-time Future Imagination?}}
\newblock In \emph{NeurIPS}, 2026.

\bibitem[Zhao et~al.(2023)Zhao, Kumar, Levine, and Finn]{zhao2023act}
Tony~Z. Zhao, Vikash Kumar, Sergey Levine, and Chelsea Finn.
\newblock {\href{https://www.roboticsproceedings.org/rss19/p016.html}{Learning
  Fine-Grained Bimanual Manipulation with Low-Cost Hardware}}.
\newblock In \emph{Robotics: Science and Systems}, 2023.
\newblock \doi{10.15607/RSS.2023.XIX.016}.

\bibitem[Zitkovich et~al.(2023)Zitkovich, Yu, Xu, et~al.]{brohan2023rt2}
Brianna Zitkovich, Tianhe Yu, Sichun Xu, et~al.
\newblock {\href{https://proceedings.mlr.press/v229/zitkovich23a.html}{RT-2:
  Vision-Language-Action Models Transfer Web Knowledge to Robotic Control}}.
\newblock In \emph{CoRL}, volume 229, pages 2165--2183, 2023.

\end{thebibliography}
